\documentclass[a4paper]{article}
\usepackage{ISCSLP2026}
\usepackage{ifthen}
\usepackage{threeparttable}
\usepackage{amsmath}
\usepackage{etoolbox}

\newboolean{blind}
\setboolean{blind}{true}
\title{Zero-Shot Pronunciation Assessment Using Pre-trained Spoken Language Models}
\name{
	\ifthenelse{\boolean{blind}}
	{Pei Chin Tsai$^1$, Liang-Hsuan Tseng$^1$, Hung-yi Lee$^{1,*}$}
}
\address{
  \ifthenelse{\boolean{blind}}
  {
  	$^1$National Taiwan University\\
    \textit{*Corresponding author}
  }
}

\email{
	\ifthenelse{\boolean{blind}}
	{peggytsai0505@gmail.com, hungyilee@ntu.edu.tw}
}

\begin{document}

\maketitle
\begin{abstract}
Pronunciation assessment is essential for second language learning, yet it remains unclear whether spoken language models (SLMs) can provide useful training-free signals for this task. This paper investigates four SLMs---GSLM, TWIST, TASLM, and Flow-SLM---by correlating their likelihood-based scores with human annotations across three pronunciation dimensions: accuracy, fluency, and prosody. Results indicate that some SLMs, such as TASLM and TWIST, exhibit moderate sensitivity to pronunciation quality, while others lag substantially behind. Further analysis suggests that the preservation of non-linguistic speech features and the underlying data distribution may be key factors affecting SLM-based pronunciation assessment. Although current SLMs still underperform compared with state-of-the-art pronunciation assessment methods, their training-free results reveal a sensitivity to pronunciation quality that may inform future developments of L2 pronunciation assessment systems.
\end{abstract}


\section{Introduction}
Spoken language models~\footnote{The term Spoken Language Model (SLM) is not yet standardized and has been used to describe speech-only language models, joint speech--text language models, and speech-aware language models that combine speech encoders with text LLMs \cite{arora2026landscapespokenlanguagemodels}. In this work, we define SLMs as end-to-end, speech-to-speech models capable of generating audio.} (SLMs), analogous to LLMs, are end-to-end, speech-to-speech generative models \cite{lakhotia-etal-2021-generative, chou2025flowslmjointlearninglinguistic, tseng2026tastetextalignedspeechtokenization, lin2025alignslmtextlessspokenlanguage}. While a conventional speech pipeline transcribes audio to text, reasons over that text, and synthesizes speech back, SLMs operate end-to-end within the acoustic domain. They discretize continuous waveforms into units in a way that retains paralinguistic information such as pitch, stress, and prosody \cite{tseng2026tastetextalignedspeechtokenization}. Given these paralinguistic abilities, we were curious whether these capabilities translated to another well-discussed signal-processing task: pronunciation assessment. As such, in this paper we probe pre-trained SLMs to answer whether they encode relevant information regarding the pronunciation of speech that could indicate downstream potential for a task they were never explicitly trained on: assessing the pronunciation of second-language (L2) speakers.

The way SLMs are evaluated has evolved in step with these capabilities. The prevailing method is likelihood-based: a model is judged by whether it assigns higher probability to correct than to incorrect speech, using lexical and syntactic probes (e.g., sWUGGY and sBLIMP) and spoken adaptations of the StoryCloze benchmark for semantic coherence \cite{hassid2024textuallypretrainedspeechlanguage,arora2026landscapespokenlanguagemodels}. Complementary benchmarks such as SALMon probe sensitivity to acoustic factors---background noise, speaker identity, room acoustics, and emotional consistency---that text-based evaluation cannot capture \cite{maimon2025salmonsuiteacousticlanguage}. Collectively, this work establishes that SLMs encode fine-grained acoustic and linguistic structure. To our knowledge, however, this likelihood-based sensitivity has not been examined as a signal for \emph{pronunciation quality}, leaving open whether the priors SLMs acquire from native speech transfer to judging non-native pronunciation.

To fill this research gap, we probe SLMs' sensitivity to pronunciation information---specifically an awareness of mispronunciation in second language speaker speech---by tasking SLMs with scoring a dataset of audio files varying in pronunciation accuracy. Afterward, we compare the resulting assessments to those of human pronunciation experts, using Pearson's correlation coefficient (PCC) as a metric to determine how closely SLM scores are aligned with expert scores.

This paper seeks to answer the following research questions:
\begin{enumerate}
    \item To what extent are spoken language models (SLMs) capable of accurately assessing the English pronunciation of second language speakers?
    \item What features of a spoken language model affect its ability to accurately assess English pronunciation?
\end{enumerate}
Our research makes the following contributions:
\begin{itemize}
    \item A head-to-head, training-free comparison of four SLM families (GSLM, TWIST, TASLM, Flow-SLM) on perplexity-based pronunciation scoring.
    \item Architecture-level analysis: providing speculative hypotheses about each model's correlation profile according to its design choices.
\end{itemize}

\begin{figure*}
    \centering
    \includegraphics[width=1\linewidth]{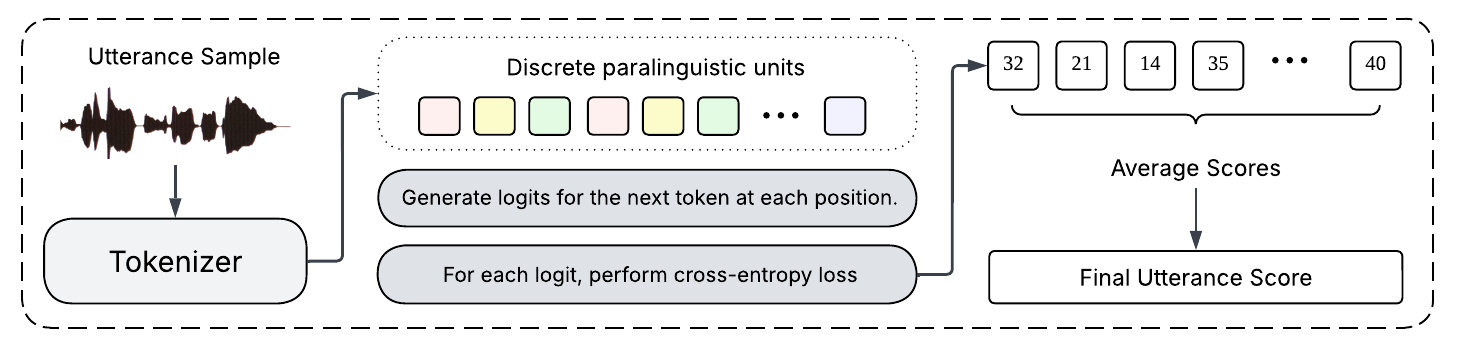}
    \caption{How log perplexity is calculated and used as pronunciation assessment score for each utterance.}
    \label{fig:method_figure}
\end{figure*}

\section{Related Work}
In recent years, generative spoken-dialogue systems have become increasingly common in second-language (L2) learning. However, while platforms such as Duolingo, Rosetta Stone, and Babbel provide accessible oral practice, their pronunciation assessment capabilities remain limited. Most rely on a cascaded pipeline---automatic speech recognition (ASR), a text-based large language model (LLM), and text-to-speech (TTS)---rather than an end-to-end speech model. As a result, pronunciation, intonation, and emotional nuances may be lost or insufficiently evaluated \cite{li2026wavbench}.

Removing the text conversion bottleneck motivates acoustic-only pronunciation assessment methods. A classical approach is the likelihood-based Goodness of Pronunciation (GoP) score \cite{Witt2000PhonelevelPS}, which uses forced alignment to map phonemes to audio segments and computes posterior probabilities over phones at each segment via a softmax classifier. Mispronunciation is detected by comparing the most probable phone with the aligned reference phone, where a large discrepancy indicates poor pronunciation. Further developments regarding the classic GoP method have significantly improved its performance---such as modifying the classification step to include consideration of allophones \cite{choi-etal-2025-leveraging}, replacing the softmax-based scoring with logit-based scoring \cite{Parikh_2025}, or removing the need for segmentation altogether \cite{Cao_2026}. 

More recently, transformer-based approaches have enabled multi-dimensional pronunciation assessment. GOPT expanded traditional GoP beyond phoneme-level accuracy to dimensions such as fluency and prosody \cite{Gong_2022}. Multimodal Large Language Models (MLLMs), which combine audio encoders with text-based LLMs, have further enabled pronunciation grading without transcripts or alignment \cite{Parikh_2025}. Both zero-shot \cite{Parikh_2025, banno2025naturallanguagebasedassessmentl2} and fine-tuned \cite{wang2025finetuninglargemultimodalmodels} variants have been explored, with LoRA-fine-tuned speech MLLMs achieving state-of-the-art performance in Mispronunciation Detection and Diagnosis (MDD) \cite{ahn2025englishpronunciationevaluationcomplex}.

As a relatively novel architecture, pre-trained spoken language models have the potential to improve pronunciation assessment by uniquely operating entirely within the acoustic domain and having training-free off-the-shelf usability. By bypassing the "text-bottleneck," these architectures maintain a richer representation of the original signal compared to cascaded ASR systems. As noted by Arora et al. \cite{arora2026landscapespokenlanguagemodels}, this speech-driven framework extends the reach of language modeling to unwritten or low-resource dialects. 

Our investigation approach occupies a previously unstudied position: zero-shot perplexity scoring from pre-trained SLMs, without alignment, fine-tuning, or rubric understanding. We use this setup to probe a distinct research question---whether learned native-speech priors transfer to L2 pronunciation judgement---and to map which SLM architectural choices most support such transfer.

\section{Method}
 Audio samples from a dataset are given to distinct SLMs. Each model assigns a per-utterance score to the input audio. For autoregressive token-based models, this score is log perplexity, computed from the average value of the model's negative log-probabilities over its tokenization of that audio; for the acoustic Flow-SLM stream, it is the average flow-matching loss. The pipeline of perplexity-based score generation is outlined in Figure \ref{fig:method_figure}.

More specifically, let an utterance be tokenized by a model into a sequence
$X = (x_1, x_2, \dots, x_N)$. The pronunciation score is the average
cross-entropy loss over these tokens, obtained through teacher forcing, which is
equivalent to log perplexity:
\begin{equation}
\label{eq:ppl}
\log \mathrm{PPL}(X)
=
-\frac{1}{N}
\sum_{i=1}^{N}
\log p_{\theta}\!\left(x_i \mid x_{<i}\right),
\end{equation}
where $p_{\theta}(x_i \mid x_{<i})$ is the probability the model assigns to token
$x_i$ given its preceding context $x_{<i}$, and $N$ is the number of tokens in
the utterance.

For the continuous acoustic stream of Flow-SLM \cite{chou2025flowslmjointlearninglinguistic}, no discrete token probabilities are available. Therefore, instead of log perplexity, we use the model's average flow-matching loss as an analogous confidence score. Lower flow-matching loss indicates that the utterance is more consistent with the acoustic patterns learned during pretraining. The Flow-SLM outputs are stored as negated losses and were sign-corrected to the loss convention used throughout.

Finally, we compare these model-derived utterance-level scores with human-annotated pronunciation scores for the same utterances. The human annotations cover four dimensions: accuracy, fluency, prosody, and completeness. For each model and each pronunciation dimension, we compute the correlation between the model score and the human score. These correlations serve as the final evaluation metrics, reflecting how sensitive each SLM-based score is to differences in pronunciation quality.

\section{Experiment Setup}

% dataset
\subsection{Dataset}

We use the Speechocean762 dataset, a corpus containing 5000 audio samples of utterances from English language learners with a Mandarin native tongue (128 adults and 122 children, 125 females and 125 males). 20 audio samples are available for each speaker. Annotated scores for each sample are provided in 4 dimensions---accuracy, fluency, prosody, and completeness \cite{zhang2021speechocean762opensourcenonnativeenglish}. It is used in several other papers for pronunciation-related research \cite{Gong_2022,Parikh_2025,ahn2025englishpronunciationevaluationcomplex}.
In the following experiments, 4980/5000 samples and 249/250 speakers were used from Speechocean762 due to corruption occurring in the samples of speaker 1076. Speaker distribution is as follows: around 2,560 adult and 2,420 child utterances, 2,500 female and 2,480 male. We do not consider completeness in our experiments due to a ceiling effect in the annotations.

% SLMs and metrics
\subsection{Evaluated Models}
We chose the 4 models for this research due to the distinct features and structures of their architectures. Performance was evaluated using the Pearson correlation coefficient (PCC) between model-produced and ground-truth scores---a negative correlation indicates positive model performance, as lower losses are expected to correlate with higher scores in an ideal situation.

\begin{itemize}
    \item The GSLM \cite{lakhotia-etal-2021-generative} consists of three main components: (1) an encoder that converts speech into discrete acoustic tokens, (2) a language model that processes these tokens, and (3) a decoder that synthesizes audio from tokens. The type of GSLM used in this paper is built on the foundation of the HuBERT tokenizer, which was highest-performing in Lakhotia et al.'s research.
    
    \item TWIST trains SLMs using a pre-trained text model refitted with speech tokens \cite{hassid2024textuallypretrainedspeechlanguage}. Through metrics such as perplexity and evaluating grammar, the TWIST model showed substantial improvement in pattern recognition in speech, indicating the importance of text-assisted SLMs.

    \item TASLM \cite{tseng2026tastetextalignedspeechtokenization} is one of the newest SLM models. TASLM's tokenizer---the TASTE tokenizer---generates representations via a pre-trained speech encoder that include phonetic and acoustic information. These representations are aggregated into sequences of speech tokens that perfectly match the length of text tokens generated simultaneously by another ASR model. These tokens are then merged into rich acoustic-text tokens for reconstructing speaking audio.\footnote{TASLM was developed by the authors’ research group. We report it under the same protocol as the other systems and draw no claims that depend on its ranking.}

    \item Flow-SLM \cite{chou2025flowslmjointlearninglinguistic} adopts a dual-head architecture for speech modeling. In addition to processing pseudo-text speech tokens in the form of discrete semantic representations (hereafter referred to as $\text{Flow-SLM}_{semantic}$), the model concurrently generates continuous acoustic representations that capture detailed acoustic characteristics of the input speech signal via flow-matching, hereafter referred to as $\text{Flow-SLM}_{acoustic}$. As flow-matching-produced MSE losses differ slightly across model runs, we always use the averaged value of 10 runs with a standard deviation of less than 0.02.
\end{itemize}

\subsection{Model Configuration}
As detailed in Table~\ref{tab:model_configurations}, we utilized the pre-trained checkpoints for GSLM, TWIST, TASLM, and Flow-SLM. To ensure fair comparison and reproducibility, all models were evaluated using their default architectural configurations and tokenizer vocabulary sizes as proposed in their respective original works \cite{lakhotia-etal-2021-generative, hassid2024textuallypretrainedspeechlanguage, tseng2026tastetextalignedspeechtokenization, chou2025flowslmjointlearninglinguistic}. Custom scripts were developed to extract log perplexity values and compute correlations between model outputs and human-annotated scores. PyTorch was used as the primary framework for model execution.

\section{Results}
\subsection{Main Results}
\subsubsection{Accuracy}
Correlation results for all dimensions are presented in Table~\ref{tab:correlation_results}. Speechocean defines "accuracy" as how accurate the phonemes were pronounced. Overall, TASLM and TWIST produced the best results, followed by $\text{Flow-SLM}_{semantic}$, though with a decent gap between the two former and the latter. TASLM and TWIST both incorporate text-assisted representations, which may have been advantageous here. GSLM's performance was extremely poor, having no informative correlation with the human-annotated scores. We hypothesize this to be due to the lack of non-semantic features captured in GSLM's architecture, which ignores them for optimization. However, as the four models differ in several ways, such as tokenizer design and pre-training data, we cannot diagnose with certainty how much certain aspects of architecture affected the results. While we include $\text{Flow-SLM}_{acoustic}$'s performance in the table, the trend of correlation in the wrong direction continues across experiments, suggesting that flow-matching loss should not be read as a likelihood-like fit measure. We therefore exclude the acoustic branch from the following analysis experiment tables.
\begin{table}[t]
\centering
\begin{threeparttable}
\caption{Model configurations of the evaluated SLMs.}
\label{tab:model_configurations}
\footnotesize
\begin{tabular}{l l c}
\hline
Model Abbr. & Model Name & Parameters \\
\hline
GSLM & GSLM \cite{lakhotia-etal-2021-generative}\tnote{a} & $\approx$151M \\
TWIST & TWIST-1.3B \cite{hassid2024textuallypretrainedspeechlanguage} & 1.3B \\
TASLM & TASLM-1B \cite{tseng2026tastetextalignedspeechtokenization}\tnote{b} & 1.3B \\
$\text{Flow-SLM}_{semantic}$ & Flow-SLM-1B ext. \cite{chou2025flowslmjointlearninglinguistic} & $\approx$1B \\
$\text{Flow-SLM}_{acoustic}$ & Flow-SLM-1B ext. \cite{chou2025flowslmjointlearninglinguistic} & $\approx$1B \\
\hline
\end{tabular}

\begin{tablenotes}
\footnotesize
\item[a] Based on HuBERT100.
\item[b] Based on LLaMA 3.2-1B.
\end{tablenotes}
\end{threeparttable}
\end{table}
% subscript to prevent whitespace, left align model names, under PCC add a line, param size as another column
\begin{table}[t]
    \centering
\begin{threeparttable}
    \footnotesize
\caption{Pearson's correlation coefficient (PCC) results of SLM-predicted scores and human-annotated scores}
\label{tab:correlation_results}
    \begin{tabular}{cccc}\toprule
         Model Name& \multicolumn{3}{c}{PCC Values}\\
 & ACC& FLU\tnote{a}& PRO\tnote{a}\\\midrule
         GSLM& 0.05& 0.07& 0.06\\
         TWIST& \textbf{-0.29}& -0.25& -0.27\\
         TASLM& -0.28& \textbf{-0.35}& \textbf{-0.34}\\
         $\text{Flow-SLM}_{semantic}$ & -0.19& -0.14& -0.16\\
         $\text{Flow-SLM}_{acoustic}$ & 0.23& 0.26& 0.23\\ \bottomrule
    \end{tabular}

\begin{tablenotes}
    \item[a] (ACC = Accuracy, FLU = Fluency, PRO = Prosody)
\end{tablenotes}

\end{threeparttable}
\end{table}

\subsubsection{Fluency}
Speechocean defines fluency as the smoothness of speech---the level of stammering and stuttering, for instance. TASLM outperforms the other models, followed by TWIST and $\text{Flow-SLM}_{semantic}$. GSLM remains the weakest model by a wide margin. TASLM's lead may be hypothesized to be due to its unique sensitivity to time, with duration information encoded in its hybrid acoustic-text tokens.

\setlength{\tabcolsep}{10pt}
\begin{table}[t]
    \centering
\begin{threeparttable}
    \footnotesize
\caption{Pearson's correlation coefficient (PCC) analysis of effects of parameter scaling on SLM performance}
\label{tab:correlation_results_scaling}
    \begin{tabular}{llccc}\toprule
         Model  &Size&\multicolumn{3}{c}{PCC Values}\\\midrule
   && ACC& FLU\tnote{a}& PRO\tnote{a}\\\midrule
         TWIST&370M& \textbf{-0.30}& \textbf{-0.26}& \textbf{-0.28}\\
         TWIST&1.3B& -0.29& -0.25& -0.27\\
 TWIST&7B& -0.27& -0.23& -0.25\\\midrule
  Flow-SLM$_S$\tnote{b}&270M& -0.19& -0.16& -0.18\\
   Flow-SLM$_S$\tnote{b}&1B& -0.18& -0.14& -0.16\\
Flow-SLM$_S$\tnote{b}&1Bext& -0.19& -0.14& -0.16\\
    \end{tabular}

\begin{tablenotes}
    \item[a] (ACC = Accuracy, FLU = Fluency, PRO = Prosody)
    \item[b] Semantic representations
\end{tablenotes}

\end{threeparttable}
\end{table}

\setlength{\tabcolsep}{3pt}

\begin{table}
    \centering
\begin{threeparttable}
    \footnotesize
    \caption{Pearson's correlation coefficient (PCC) analysis of effects of age on SLM performance}
\label{tab:correlation_results_age}
    \begin{tabular}{llcccccc}\toprule
         Model &Size&  \multicolumn{6}{c}{PCC Values}\\\midrule
  && \multicolumn{2}{c}{ACC}& \multicolumn{2}{c}{FLU\tnote{a}}& \multicolumn{2}{c}{PRO}\\\midrule
 Age&& $<$18& $\geq$18 & $<$18& $\geq$18 & $<$18& $\geq$18\\\midrule
         GSLM  &&  0.04&  0.07 &  0.05&  0.09 &  0.05&  0.07\\
         TWIST&370M&  -0.27&  -0.28&  \textbf{-0.21}&  -0.21&  \textbf{-0.23}&  -0.24\\
         TWIST&1.3B&  \textbf{-0.31}&  -0.36&  -0.19&  -0.33&  \textbf{-0.23}&  -0.35\\
         TASLM  &&  -0.07&  \textbf{-0.46}&  -0.19&  \textbf{-0.49}&  -0.18&  \textbf{-0.48}\\
          Flow-SLM$_S$\tnote{b} & 270M& -0.15& -0.29& -0.07& -0.25& -0.08& -0.28\\

         Flow-SLM$_S$\tnote{b} &1Bext&  -0.15&  -0.29&  -0.05&  -0.24&  -0.06&  -0.27\\
    \end{tabular}
    
\begin{tablenotes}
    \item[a] (ACC = Accuracy, FLU = Fluency, PRO = Prosody)
    \item[b] Semantic representations
\end{tablenotes}
\end{threeparttable}
\end{table}

\subsubsection{Prosody}
Speechocean defines prosody as the accuracy of speaker intonation, or placing emphasis appropriately within an utterance. TASLM outperforms other models, followed by TWIST and $\text{Flow-SLM}_{semantic}$. TASLM's performance could suggest an advantage of the distinct dataset that it was trained on---the Emilia dataset, which uses more real-world data in contrast to other common, less diverse audiobook-based datasets like LibriSpeech, LibriTTS, Multilingual LibriSpeech (MLS). TWIST performs consistently across the fluency and prosody dimensions. We infer that text-assisted tokenization may be able to capture both the temporal smoothness and spoken quality of individual phones, including an evaluation of inflection accuracy.

\subsection{Analysis}

\subsubsection{Parameter Scaling Analysis}
To better understand model behavior, we conduct a scaling analysis across model sizes (Table~\ref{tab:correlation_results_scaling}). TWIST shows a slight inverse scaling trend, with the smallest variant marginally ahead, though the differences fall within the confidence intervals. For Flow-SLM, semantic-token correlations also remain relatively stable across model sizes.

\subsubsection{Gender-based Analysis}
We attempted to investigate the effects of speaker gender on model performance across all models and dimensions; no difference survives a speaker-level significance test (smallest p = 0.22), and we therefore make no claims about gender.

\subsubsection{Age-based Analysis}
Similarly, we analyze the impact of speaker age by splitting the dataset into child and adult cohorts of comparable size in Table \ref{tab:correlation_results_age}. Score distributions clustered around a median of 8.0 (IQR=[6.0, 9.0] for adults and IQR=[8.0, 9.0] for children). TWIST shows the most stable behavior across age groups and consistently outperforms other models on the child subset, with the 1.3B variant achieving up to a 0.24-point advantage in some dimensions. In contrast, TASLM and Flow-SLM variants degrade in performance on the child subset. TASLM drops to 0.07 in magnitude on Accuracy for children, a value not distinguishable from zero; the child–adult difference was verified as significant (p = 0.0007, speaker-level test).

On the adult subset, TASLM performs best overall, reaching a peak correlation of 0.48 in magnitude on Prosody. $\text{Flow-SLM}_{semantic}$ also improves notably. To explain this discrepancy, we observe that adult speakers receive lower human expert scores on average, suggesting that TASLM and Flow-SLM may be more sensitive to lower-quality pronunciation or exhibit a downward scoring bias. The exact mechanism behind this effect remains unclear.

\subsection{Comparison with Prior Zero-Shot Work}
The perplexity-based scoring examined here can be compared with recent, similarly zero-shot, speech-LLM evaluation on the same Speechocean762 benchmark. Parikh et al. \cite{parikh2025rubric} evaluate Qwen2-Audio-7B-Instruct in a zero-shot, rubric-prompted setting, reporting correlations of 0.206 (accuracy), 0.053 (fluency), and 0.140 (prosody) in magnitude. Despite using a 7B instruction-tuned multimodal model with access to reference transcripts, its fluency and prosody correlations are substantially lower than TASLM's, while accuracy is also below TASLM (0.28 in magnitude). Unlike their rubric-based scoring, our method directly uses intrinsic perplexity from speech-native tokens without prompts or task-specific tuning. This suggests that perplexity signals may better capture fluency and prosody than rubric-prompted MLLMs in a zero-shot setting.

\section {Limitations}
This study has several limitations. First, evaluation is limited to a single sentence-level corpus (Speechocean762) of Mandarin-L1 English learners, and generalization to spontaneous speech, other first languages, or different proficiency distributions remains untested. Second, our framework produces a single intrinsic perplexity signal, providing correlation with expert scores rather than fine-grained feedback. Third, while correlations are encouraging, they remain insufficient for standalone deployment, and current SLMs should be viewed as a complementary signal rather than a replacement for existing assessment methods. Finally, we concede that the signal extracted from our likelihood-based evaluation of SLMs via PCC may be influenced by several types of information irrelevant to pronunciation quality, including the model's implicit biases towards certain speakers due to accent severity, gender, age, speaking rate, or audio quality. However, by selecting a dataset with speakers from roughly the same demographic and possessing similar regional accents, we hope to minimize these confounds.

\section{Conclusion}
In conclusion, SLMs exhibit moderate sensitivity to pronunciation quality in second-language learner speech, performing best in detecting disfluency. TASLM achieved the strongest correlations on fluency and prosody, with TWIST comparable on accuracy; $\text{Flow-SLM}_{semantic}$ showed moderate performance and GSLM lagged substantially. Interpretations regarding these models' architectural design differences could suggest that duration sensitivity and text-assisted speech representations are beneficial for pronunciation assessment, but are limited to speculation due to potential influence from irrelevant factors.

The role of spoken language models in L2 learning assistance is promising but still in its early stages. This work contributes to the growing understanding of how spoken language models may support pronunciation assessment.
\bibliographystyle{IEEEtran}
\bibliography{mybib}

\end{document}